\documentclass[letterpaper]{article}
\usepackage{aaai2027}
\usepackage[hyphens]{url}
\usepackage{graphicx}
\usepackage{natbib}
\usepackage{caption}
\usepackage{amsmath,amssymb}
\usepackage{booktabs}
\title{Beyond Region Mixing: RetinaMorph for Constraint-Preserving Lesion Augmentation in Retinal OCT}
\author{Yue Zhang, Xiaoming Liu\thanks{Corresponding author.}, Yicheng Qi, Jinxin Liang}
\affiliations{School of Computer Science and Technology\\
Wuhan University of Science and Technology, Wuhan, China\\
zyue0202@wust.edu.cn, lxmspace@gmail.com}
\begin{document}
\maketitle

\begin{abstract}
Region-mixing augmentation, including CutMix, Copy-Paste, and LesionMix, transfers annotated local content
across cases. In retinal optical coherence tomography (OCT), however, lesions occur in specific layer
compartments and may displace several neighboring interfaces. Direct transfer can therefore produce samples
in which the lesion appearance, layer boundaries, and lesion mask no longer describe the same anatomy. We
present RetinaMorph, a structure-first framework that treats OCT lesion augmentation as the coupled
construction of lesion-conditioned anatomy and its matched local observation. In real cases, RetinaMorph compares the observed retinal boundaries with their estimated positions in the absence of the lesion. The differences reveal how neighboring boundaries move together. RetinaMorph adapts these displacement patterns to the lesion shape and local layer configuration. It aligns normal OCT texture with the resulting anatomy and uses a same-class reference to guide local diffusion within the editable support. The resulting
OCT image, complete layer labels, and lesion mask therefore share the same anatomical configuration.
On DukeDME and Aier-AMD, RetinaMorph achieves the lowest thickness-distribution distance with zero observed boundary-order violations. It also achieves the best mean performance across all four segmentation metrics on both datasets.
\end{abstract}

\section{Introduction}
Region-mixing augmentations such as CutMix, Copy-Paste, and LesionMix~\citep{yun2019cutmix,ghiasi2021simple,basaran2024lesionmix} assume that transferred content fits the unchanged host anatomy. In retinal optical coherence tomography (OCT), retinal layer segmentation~\citep{liu2019structured} and biomarker segmentation~\citep{liu2023tssk} are closely linked. Layer boundaries provide a spatial reference for locating lesions. Lesions occupy specific compartments in an ordered layer system and can displace neighboring boundaries~\citep{chiu2015duke,bogunovic2019retouch}. Pasting a lesion and its mask into a healthy scan leaves the host layer labels tracing an undeformed retina. Even if boundary order is preserved, the two labels give conflicting supervision for joint layer--lesion segmentation. Valid augmentation therefore requires constructing lesion-induced host deformation, local appearance, and aligned annotations jointly.

Constructing a valid lesion sample involves three challenges. First, the retinal interfaces crossing a
lesion region have already been displaced by the lesion and therefore cannot reveal the local layer
configuration that would exist without it. Second, even lesions of the same class can occupy different layer
compartments, contact different interfaces, and produce different displacement patterns. A single
class-average deformation cannot represent this variation, whereas directly predicting every boundary
coordinate is unstable when few scans have both layer and lesion annotations. Third, geometric warping can
move existing retinal texture into a new layer configuration, but it cannot create lesion-specific OCT
appearance. Whole-image synthesis can generate such appearance, but may also modify normal regions that
should remain unchanged.

\begin{figure*}[t]
\centering
\includegraphics[width=\textwidth]{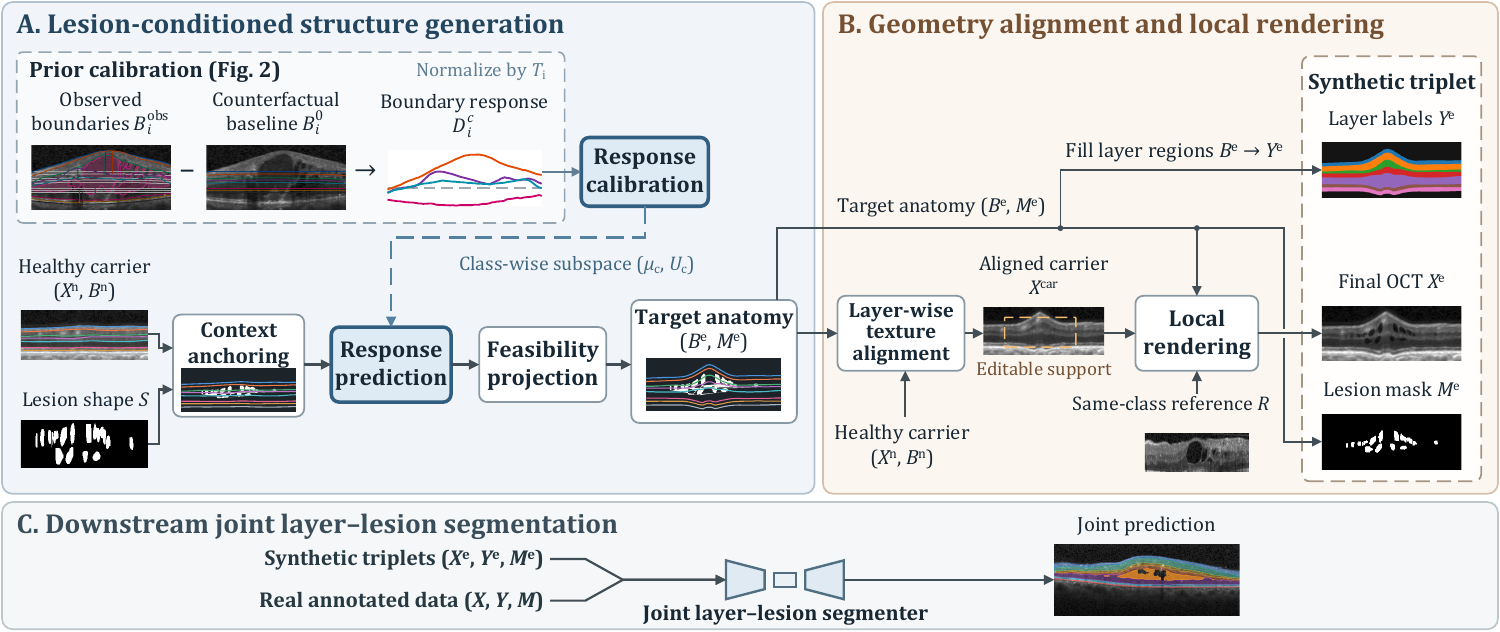}
\caption{Overview of RetinaMorph. (A) Prior calibration estimates counterfactual baselines (Fig.~\ref{fig:calibration}A). Response calibration learns a class-wise subspace of boundary responses (Fig.~\ref{fig:calibration}B). Context anchoring places the lesion shape $S$ in a healthy carrier $(X^n,B^n)$. Response prediction uses the subspace and local context to estimate displacements. Feasibility projection and mask remapping yield the target anatomy $(B^e,M^e)$. (B) Layer-wise texture alignment warps $X^n$ to match $B^e$, yielding $X^{\mathrm{car}}$. The same boundaries define $Y^e$. Local rendering uses $(B^e,M^e)$ and a \mbox{same-class} reference $R$ to synthesize lesion appearance within the editable support. Blending with $X^{\mathrm{car}}$ yields the final~OCT~$X^e$. (C)~We train the joint layer--lesion segmenter on synthetic triplets $(X^e,Y^e,M^e)$ and real annotated data $(X,Y,M)$.}
\label{fig:overview}
\end{figure*}

To address these challenges, we propose RetinaMorph, a structure-first framework for constraint-preserving OCT lesion augmentation (Fig.~\ref{fig:overview}). Our central idea is to model how a lesion would deform the host retina and to use the resulting anatomy as a common reference for image synthesis and annotation. For lesion-conditioned structure generation (Fig.~\ref{fig:overview}A), we learn how neighboring retinal boundaries move together in response to a lesion. Counterfactual baselines (Fig.~\ref{fig:calibration}) allow us to estimate these displacements from real cases without requiring a lesion-free scan of the same eye. By sharing a compact set of response patterns within each lesion class, RetinaMorph can adapt the deformation to the lesion shape and local layer configuration even with limited calibration data.

To preserve normal retinal tissue, we distinguish changes in layer position from changes in OCT appearance. Even where a lesion displaces the surrounding layers, much of their original texture can still be reused. RetinaMorph combines geometry alignment and local rendering (Fig.~\ref{fig:overview}B) to retain this texture in the new layer configuration and synthesize the missing lesion appearance from a same-class reference. The resulting synthetic triplets provide consistent supervision for downstream joint layer--lesion segmentation (Fig.~\ref{fig:overview}C) because the OCT image, layer labels, and lesion mask all describe the same anatomy.

\begin{samepage}
Our contributions are threefold:
\begin{itemize}
\item We formulate OCT lesion augmentation as an instance of structure-coupled local augmentation, in which lesion-conditioned anatomy and its matched local observation must be constructed jointly rather than transferred independently.
\item We estimate coordinated boundary displacements by comparing observed boundaries with counterfactual baselines. The resulting class-wise patterns guide how the host layers deform around each lesion.
\item We combine layer-wise texture alignment with local rendering to reuse normal OCT texture and synthesize lesion appearance from a same-class reference.
\end{itemize}
\end{samepage}

\section{Related Work}
\subsection{Lesion Augmentation and OCT Structural Modeling}
CutMix, Copy-Paste, and LesionMix transfer annotated regions between images~\citep{yun2019cutmix,ghiasi2021simple,basaran2024lesionmix}, whereas RSTAug and AILS perturb styles or features to improve invariance to appearance or representation shifts~\citep{lu2025rsapower,miao2026ails}. Neither family adapts the host layer geometry. In region mixing, the original layer labels can conflict with the inserted lesion.

Learned spatial transformations and GeoGAN model deformations or label relations~\citep{zhao2019learned,mahapatra2020geogan}, yet unconstrained deformations can still violate boundary order or distort normal tissue. Topology-aware OCT segmenters constrain layer geometry~\citep{he2021structured,fazekas2026sd}. \mbox{W-UPBR} combines scribble supervision with boundary regression for retinal layer segmentation~\citep{liu2025wupbr}. RetinaMorph constrains layer deformation during augmentation using displacements learned from real cases.

\subsection{Structure-Conditioned Medical Image Synthesis}
Conditional generators use masks, anatomical maps, or boundaries to guide medical image synthesis. GAN-based
OCT methods generate retinal patches or lesion-containing scans, while diffusion models provide a flexible
framework for conditional synthesis~\citep{vidal2023oct,kugelman2021oct,ho2020ddpm,rombach2022ldm}. RetiDiff
further generates OCT scans from sampled lesion masks or structural conditions~\citep{li2025retidiff}. These
controls can guide lesion appearance, but full-scan generation may also regenerate normal tissue that is
already available in the source image.

Lesion-focused diffusion limits synthesis to the lesion region while restoring the surrounding
background~\citep{zhang2025lefusion}. However, local lesion control does not specify the complete set of
retinal interfaces that should accompany the lesion, nor does it ensure that the generated appearance agrees
with those interfaces. The remaining challenge is to preserve reusable normal OCT content while generating
lesion appearance consistent with a complete lesion-conditioned layer structure.

\section{Method}
\subsection{Problem Formulation and Overview}
Given a healthy carrier with a lesion-free OCT scan $X^n\in\mathbb{R}^{H\times W}$ and ordered boundaries $B^n=\{B_k^n\}_{k=1}^{K}$, a lesion shape $S$, and a same-class appearance reference $R$, we seek a synthetic triplet $(X^e,Y^e,M^e)$ satisfying two invariants. (i)~\emph{Anatomical coupling} requires the final OCT $X^e$, complete layer labels $Y^e$, and lesion mask $M^e$ to conform to one feasible boundary configuration $B^e$ deformed from $B^n$. (ii)~\emph{Normal-tissue preservation} requires $X^e$ to retain the aligned carrier outside the blending region.

In \emph{lesion-conditioned structure generation} (Fig.~\ref{fig:overview}A), prior calibration starts with a counterfactual baseline for each real lesion case (Fig.~\ref{fig:calibration}A). Response calibration learns a class-wise subspace $(\mu_c,U_c)$ from normalized boundary displacements (Fig.~\ref{fig:calibration}B). For a new sample, context anchoring places $S$ between compatible boundaries of the healthy carrier. Response prediction uses this context and the subspace to estimate how the boundaries move. Feasibility projection and mask remapping yield the target anatomy $(B^e,M^e)$. In \emph{geometry alignment and local rendering} (Fig.~\ref{fig:overview}B), layer-wise texture alignment warps $X^n$ to match $B^e$, yielding $X^{\mathrm{car}}$. Filling the regions between boundaries gives $Y^e$. Within the target compartment, the editable support combines $M^e$ with pixels where the warp is unreliable. Local rendering uses $(B^e,M^e)$ and $R$ to synthesize lesion appearance there. We blend the result with $X^{\mathrm{car}}$ to obtain $X^e$. For \emph{downstream joint layer--lesion segmentation} (Fig.~\ref{fig:overview}C), offline synthetic triplets augment real annotated data $(X,Y,M)$.

\subsection{Lesion-Conditioned Structure Generation}
\begin{figure}[t]
\centering
\includegraphics[width=\columnwidth]{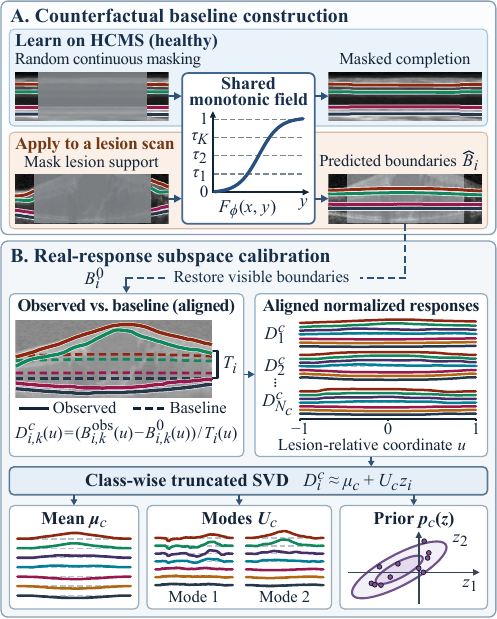}
\caption{Calibrating the boundary-response prior. (A) A shared monotonic field $F_\phi$ learns to complete masked boundaries on healthy HCMS scans. The lower right shows predicted boundaries $\widehat B_i$ for a lesion scan. We average eight predictions in the masked columns and restore observed boundaries elsewhere to obtain $B_i^0$. (B) We align displacements by lesion location and normalize them by local baseline thickness $T_i(u)$. The overlay shows four interfaces. Response traces are offset for clarity. Class-wise truncated SVD yields modes $U_c$ around the mean $\mu_c$. The fitted coefficients determine the prior $p_c(z)$.}
\label{fig:calibration}
\end{figure}

Because target datasets follow different layer-annotation protocols, we perform all structural operations in the ordered boundary space of each target branch. Figure~\ref{fig:calibration} details the prior calibration step in Fig.~\ref{fig:overview}A. It illustrates counterfactual baseline construction (Fig.~\ref{fig:calibration}A) and response calibration (Fig.~\ref{fig:calibration}B).

\paragraph{Counterfactual baseline.}
The boundaries inside a lesion already contain lesion-induced deformation and cannot provide a lesion-free
reference. Completing each interface independently is also unsuitable because the interfaces form one
ordered layer system. RetinaMorph therefore hides the lesion support and jointly recovers the missing
boundaries through the shared monotonic field shown in Fig.~\ref{fig:calibration}.

Each case is first flattened using an outer-retinal reference estimated outside the hidden
region~\citep{lang2013boundary}. The visible boundary values and their visibility mask form the completion
context. Given the visible context of case $i$, the model predicts a positive density
$\rho_{\phi,i}(x,y)=\operatorname{softplus}(f_\phi(x,y,C_{\mathrm{vis},i}))+\varepsilon$. The cumulative
field and its decoded boundaries are
\begin{equation}\label{eq:field}
\begin{aligned}
 F_{\phi,i}(x,y)&=\frac{\int_0^y\rho_{\phi,i}(x,s)\,ds}
                        {\int_0^{H-1}\rho_{\phi,i}(x,s)\,ds},\\
 \hat{B}_{i,k}(x)&=F_{\phi,i}^{-1}(x,\tau_k).
\end{aligned}
\end{equation}
The fixed levels satisfy $0<\tau_1<\cdots<\tau_K<1$. The positive density makes the field monotonic, and the ordered levels prevent boundary crossings.

The field is trained on HCMS through random continuous masking and masked completion. For each annotated lesion scan, we average eight stochastic predictions at masked positions and restore the observed boundaries elsewhere. We measure lesion-induced displacement relative to the resulting counterfactual baseline $B_i^0$ (Fig.~\ref{fig:calibration}A).

\paragraph{Response calibration.}
Responses from different cases are aligned around the lesion, expressed in the lesion-relative lateral
coordinate $u$, and normalized by the local retinal thickness $T_i(u)$ of the counterfactual baseline. For case $i$ of class $c$, the
normalized response and its class-wise factorization are
\begin{equation}\label{eq:subspace}
\begin{aligned}
 D^c_{i,k}(u)&=\frac{B^{\mathrm{obs}}_{i,k}(u)-B^0_{i,k}(u)}{T_i(u)},\\
 D^c_i&\simeq \mu_c+U_c z_i.
\end{aligned}
\end{equation}
The mean response $\mu_c$ and the modes in $U_c$ define the class-wise subspace. We estimate the prior $p_c(z)$ from the fitted coefficients $\{z_i\}$.

\paragraph{Context anchoring.}
We crop the lesion shape $S$ from a source mask. Placement patterns from annotated cases guide its position between class-compatible boundaries of the healthy carrier $(X^n,B^n)$. The occupied layer interval, nearby boundary contacts, and local retinal thickness define the lesion--layer context. This placement is temporary. The final lesion mask is
reconstructed only after the target boundaries have been obtained.

\paragraph{Response prediction.}
A 1D network predicts subspace coefficients $z$, amplitude $\alpha$, and lateral scale $s$ from the lesion--layer context. It also predicts the response-basis gate $\beta$ and a gate $a_k$ for each boundary. Let $u_x$ denote the lesion-relative coordinate of host column $x$. The normalized response of boundary $k$ at $x$ is
\begin{equation}\label{eq:prediction}
 \widehat{D}_k(x)=a_k w(x)\alpha
 \bigl[\mu_{c,k}(u_x)+\bigl(U_c(\beta\odot z)\bigr)_k(u_x)\bigr].
\end{equation}
The gated coefficients $\beta\odot z$ weight the modes in $U_c$. The boundary gate $a_k$ scales the motion of boundary $k$. Both gates adapt the response to the host layers. The lesion width and $s$ set the lateral scale of the lesion-relative coordinate $u_x$. The center of the placed lesion sets its origin. We compute the cosine window $w(x)$ from $u_x$ to taper the response to zero at the edges of the predicted range. For $|u_x|>1$, the window is zero.

\paragraph{Feasibility projection.}
The normalized response is restored to the carrier scale and added to its boundaries:
\begin{equation}\label{eq:projection}
 B^e=\Pi_{\mathcal F}\bigl(B^n+T^n\odot\widehat{D}\bigr),
\end{equation}
where $T^n$ is the carrier thickness profile. Feasibility projection enforces boundary order and layer-thickness limits within the image. It smooths the displacements and tapers them to zero beyond the lesion neighborhood.

In lesion-mask reconstruction, the lesion shape $S$ is remapped between the class-compatible target boundaries and rasterized as $M^e$, completing the target anatomy $(B^e, M^e)$.
The final mask therefore follows the generated structure rather than retaining the source lesion's absolute
position. Candidates exceeding calibrated response ranges or projection tolerances are filtered out during offline synthesis.

\subsection{Geometry Alignment and Local Rendering}
Layer-wise texture alignment transfers healthy tissue texture to the target anatomy. Local rendering then applies structure- and instance-conditioned diffusion within the editable support and blends the decoded result with the aligned carrier (Fig.~\ref{fig:overview}B).

\paragraph{Layer-wise texture alignment.}
We warp each layer by inverse sampling, preserving each pixel's relative depth within its layer. For each
point $y^e$ in the target layer, the corresponding source coordinate is
\begin{equation}\label{eq:warp}
 y^n=B^n_k(x)+\frac{y^e-B^e_k(x)}{B^e_{k+1}(x)-B^e_k(x)}
       \bigl[B^n_{k+1}(x)-B^n_k(x)\bigr].
\end{equation}
Sampling $X^n$ at these coordinates produces the aligned carrier $X^{\mathrm{car}}$.

Large layer expansion or an invalid source coordinate indicates that the warp cannot supply reliable
content. Within the class-compatible layer compartment, these unreliable pixels are combined with $M^e$ to
form the editable support.

\paragraph{Local rendering.}
We crop the region enclosing the editable support from $X^{\mathrm{car}}$. The frozen VAE encoder maps this crop to the carrier latent $z^{\mathrm{car}}$. The structure condition records each pixel's relative position in the target host interval. It also captures the change in interval thickness. The frozen VAE encodes the structure map as $z^{\mathrm{str}}$. We add the lesion-class embedding to the projected features of the masked reference $R$ to obtain $r$. We downsample the editable support to obtain the latent mask $m$.

Noise prediction and outside-support restoration are
\begin{equation}\label{eq:renderer}
\begin{aligned}
 \widehat\epsilon_t&=\epsilon_\psi\bigl([z^e_t,z^{\mathrm{car}},z^{\mathrm{str}},m],t,r\bigr),\\
 z^e_t&\gets m\odot z^e_t+(1-m)\odot q(z^{\mathrm{car}},t),
\end{aligned}
\end{equation}
where $q(\cdot,t)$ is the forward diffusion process. After each denoising step, we restore the noised carrier outside the latent mask $m$.

The frozen VAE decoder converts the final latent into a rendered OCT region. A smoothed version of the
editable support blends this output with $X^{\mathrm{car}}$, while the carrier is retained outside the
blending region. The same inverse flattening transform restores the native coordinates of the rendered image $X^e$, target boundaries $B^e$, and lesion mask $M^e$.

\subsection{Learning and Sample Construction}
We train the shared monotonic field on masked HCMS boundaries. Within each target dataset, we subtract the estimated baseline from the observed boundaries of each calibration scan. We fit class-wise subspaces to the normalized displacements and use the measured responses to train the predictor. An empty lesion mask sets the predicted displacement to zero.

We freeze the VAE and train the latent U-Net, the reference encoder and its projection layer, and the lesion-class embedding. The renderer first reconstructs erased lesions using same-class references. For structural training, we warp each lesion-erased scan to its estimated baseline and back to the observed boundaries. The renderer reconstructs the original scan. Joint training alternates the two tasks. The image losses supervise local reconstruction, intensity differences from the aligned carrier in the transition band, and gradient agreement with the target.

During offline synthesis, each generated triplet $(X^e, Y^e, M^e)$ undergoes automated quality control checking boundary ordering, layer-thickness bounds, lesion placement, and calibrated response ranges. For image QC, we compare the rendered OCT with the aligned carrier outside the dilated lesion mask $M^e$. Accepted triplets are pooled once to augment $(X, Y, M)$ for downstream training.

\section{Experiments}
We evaluate structural validity and joint segmentation, then ablate individual components.

\begin{table}[t]
\centering
\normalsize
\setlength{\tabcolsep}{4pt}
\renewcommand{\arraystretch}{1.39}
\begin{tabular*}{\columnwidth}{@{\extracolsep{\fill}}lccc@{}}
\toprule
Method & BOVR$\downarrow$ & TDD$\downarrow$ & LPC$\uparrow$ \\
\midrule
\multicolumn{4}{l}{\emph{DukeDME}} \\
Copy-Paste & \textbf{0.000000} & 0.0325 & 0.1125 \\
LesionMix & \textbf{0.000000} & 0.0325 & 0.1375 \\
GeoGAN & 0.018750 & 0.0410 & 0.8750 \\
RetiDiff & 0.056250 & 0.1120 & 0.8000 \\
\textbf{RetinaMorph} & \textbf{0.000000} & \textbf{0.0243} & \textbf{1.0000} \\
\midrule
\multicolumn{4}{l}{\emph{Aier-AMD}} \\
Copy-Paste & \textbf{0.000000} & 0.0249 & 0.1917 \\
LesionMix & \textbf{0.000000} & 0.0235 & 0.1833 \\
GeoGAN & 0.056000 & 0.1850 & 0.5750 \\
RetiDiff & 0.095000 & 0.2850 & 0.4750 \\
\textbf{RetinaMorph} & \textbf{0.000000} & \textbf{0.0209} & \textbf{0.9667} \\
\bottomrule
\end{tabular*}
\caption{Structural validity of generated annotations. We evaluate 160 synthetic samples per method for the DukeDME branch and 240 for Aier-AMD.}
\label{tab:validity}
\end{table}

\subsection{Datasets}
\textbf{HCMS.} HCMS contains 1,715 normal B-scans from 35 subjects with complete retinal layer annotations~\citep{he2019hcms}. Native scans are represented at $496\times1024$, while retinal-region inputs are processed at $128\times1024$ and used as lesion-free carriers. The subject-level split contains 25 training, 5 validation, and 5 test subjects; only the training subjects are used to train the shared monotonic field.

\textbf{RETOUCH.} The 70 public training volumes provide real intraretinal fluid (IRF) and pigment epithelial detachment (PED) masks and their OCT observations~\citep{bogunovic2019retouch}. They supply lesion shapes, reconstruction targets, and appearance references, but are not used for structural-response calibration.

\textbf{DukeDME.} DukeDME contains 110 B-scans from 10 patients with complete layer annotations and a unified Fluid mask~\citep{chiu2015duke}. Following the lesion-location definitions adopted in RETOUCH~\citep{bogunovic2019retouch}, we audited the unified Fluid masks according to their position relative to the inner segment/outer segment (IS/OS) boundary. All 78 Fluid-positive scans satisfied the IRF criterion. We therefore use DukeDME as an IRF-only branch, with 2, 1, and 7 patients assigned to calibration, validation, and held-out testing.

\textbf{Aier-AMD.} We use 120 B-scans from Aier-AMD~\citep{liu2025wupbr} with complete layer and lesion annotations. We focus on choroidal neovascularization (CNV), Drusen, and PED. Our fixed split assigns 24 scans to calibration, 12 to validation, and 84 to held-out testing. The split is case-disjoint. We estimate structural responses from calibration scans and select synthesis and QC settings on the validation split. Test scans are excluded from generation and model selection. The calibration split contains 8 scans each for CNV,~Drusen,~and~PED.

HCMS provides lesion-free anatomy and carriers. Because DukeDME and Aier-AMD follow different
layer-annotation protocols, they are handled as separate synthesis branches, with HCMS annotations mapped to
the ordered boundary set of each target branch. RETOUCH supplies additional IRF and PED shapes and appearance references. Each target dataset provides calibration scans for response modeling and structure-conditioned rendering in its own boundary space. For downstream
segmentation, the calibration split serves as the real training set, the validation split is used for model
selection, and the held-out test split is used only for evaluation.

\begin{table*}[t]
\centering
\normalsize
\setlength{\tabcolsep}{5pt}
\renewcommand{\arraystretch}{1.39}
\begin{tabular*}{\textwidth}{@{\extracolsep{\fill}}lcccc@{}}
\toprule
Method & L-Dice$\uparrow$ & MAD$\downarrow$ & Les-Dice$\uparrow$ & N-Dice$\uparrow$ \\
\midrule
\multicolumn{5}{l}{\emph{DukeDME}} \\
Standard Aug. & 0.8433 $\pm$ 0.0021 & 10.57 $\pm$ 0.17 & 0.5597 $\pm$ 0.1407 & 0.8084 $\pm$ 0.0062 \\
CutMix & 0.8426 $\pm$ 0.0026 & 10.63 $\pm$ 0.21 & 0.5180 $\pm$ 0.1356 & 0.8073 $\pm$ 0.0063 \\
Copy-Paste & 0.8410 $\pm$ 0.0055 & 11.38 $\pm$ 0.28 & 0.5570 $\pm$ 0.0610 & 0.7979 $\pm$ 0.0073 \\
LesionMix & 0.8345 $\pm$ 0.0045 & 11.28 $\pm$ 0.36 & 0.6069 $\pm$ 0.0239 & 0.7917 $\pm$ 0.0080 \\
RSTAug & 0.8210 $\pm$ 0.0086 & 12.36 $\pm$ 0.69 & 0.4686 $\pm$ 0.2058 & 0.7942 $\pm$ 0.0062 \\
AILS & \underline{0.8492 $\pm$ 0.0014} & \underline{10.42 $\pm$ 0.28} & 0.5976 $\pm$ 0.0831 & 0.8057 $\pm$ 0.0025 \\
GeoGAN & 0.8408 $\pm$ 0.0016 & 10.77 $\pm$ 0.13 & \underline{0.6271 $\pm$ 0.0243} & \underline{0.8104 $\pm$ 0.0011} \\
RetiDiff & 0.8347 $\pm$ 0.0025 & 11.26 $\pm$ 0.20 & 0.5615 $\pm$ 0.0628 & 0.7992 $\pm$ 0.0031 \\
\textbf{RetinaMorph} & \textbf{0.8567 $\pm$ 0.0027} & \textbf{9.50 $\pm$ 0.22} & \textbf{0.6571 $\pm$ 0.0218} & \textbf{0.8156 $\pm$ 0.0030} \\
\midrule
\multicolumn{5}{l}{\emph{Aier-AMD}} \\
Standard Aug. & 0.7913 $\pm$ 0.0092 & 6.74 $\pm$ 0.74 & 0.1341 $\pm$ 0.0556 & 0.5682 $\pm$ 0.0114 \\
CutMix & \underline{0.8039 $\pm$ 0.0005} & \underline{5.73 $\pm$ 0.04} & 0.1325 $\pm$ 0.0530 & 0.5775 $\pm$ 0.0070 \\
Copy-Paste & 0.7843 $\pm$ 0.0072 & 7.30 $\pm$ 0.58 & 0.2690 $\pm$ 0.0496 & 0.5771 $\pm$ 0.0143 \\
LesionMix & 0.7967 $\pm$ 0.0012 & 6.30 $\pm$ 0.10 & 0.2260 $\pm$ 0.0405 & 0.5779 $\pm$ 0.0227 \\
RSTAug & 0.7761 $\pm$ 0.0152 & 7.95 $\pm$ 1.22 & 0.1099 $\pm$ 0.0359 & 0.5522 $\pm$ 0.0322 \\
AILS & 0.7977 $\pm$ 0.0052 & 6.22 $\pm$ 0.42 & 0.1465 $\pm$ 0.0449 & 0.5782 $\pm$ 0.0164 \\
GeoGAN & 0.8017 $\pm$ 0.0043 & 5.90 $\pm$ 0.34 & \underline{0.3556 $\pm$ 0.0235} & \underline{0.5909 $\pm$ 0.0089} \\
RetiDiff & 0.7843 $\pm$ 0.0076 & 7.30 $\pm$ 0.61 & 0.2359 $\pm$ 0.0393 & 0.5722 $\pm$ 0.0124 \\
\textbf{RetinaMorph} & \textbf{0.8130 $\pm$ 0.0038} & \textbf{5.00 $\pm$ 0.30} & \textbf{0.3709 $\pm$ 0.0426} & \textbf{0.6085 $\pm$ 0.0131} \\
\bottomrule
\end{tabular*}
\caption{Joint layer--lesion segmentation on DukeDME and Aier-AMD. The best results are in bold and the second-best results are underlined.}
\label{tab:downstream}
\end{table*}

\subsection{Baselines and Metrics}
For downstream segmentation in Tables~\ref{tab:downstream} and~\ref{tab:ablation}, we use U-Net. Within each dataset, we fix the real-data split, input resolution, training schedule, and model-selection rule. For methods that
explicitly construct or mix training samples, the augmentation budget is matched within each dataset branch.
Standard Aug. uses only real scans with flips, mild affine and intensity transformations, and blur. We compare
CutMix~\citep{yun2019cutmix}, Copy-Paste~\citep{ghiasi2021simple}, LesionMix~\citep{basaran2024lesionmix},
RSTAug~\citep{lu2025rsapower}, AILS~\citep{miao2026ails}, GeoGAN~\citep{mahapatra2020geogan}, and
RetiDiff~\citep{li2025retidiff}; Morph-only and Render-only are internal controls. All downstream models are
trained using AdamW for 100 epochs with an initial learning rate of $1\times10^{-4}$. The training batch
size is 24 for DukeDME and 12 for Aier-AMD. For all methods, we keep the number of optimizer updates and the
total number of training instances presented per epoch identical. For methods with offline synthesis, each epoch reuses a fixed pool of 160 synthetic samples on DukeDME or 240 on Aier-AMD. These samples replace an equal number of repeated real examples.

Boundary-order violation rate (BOVR) is the fraction of adjacent boundary gaps that are nonpositive. Thickness distribution distance (TDD) compares relative layer thickness distributions in generated and real scans. Layer-relative placement compliance (LPC) measures the fraction of generated lesion pixels lying within the empirical layer-relative support of the corresponding lesion class. In Table~\ref{tab:ablation}, response error measures the mean absolute difference between predicted and reference boundary displacements for each validation case. We normalize each difference by the local retinal thickness of the baseline before averaging to obtain the normalized error. Thickness violation rate (TVR) measures the fraction of adjacent boundary gaps below one pixel. We evaluate downstream utility using layer Dice (L-Dice), boundary mean \mbox{absolute} distance (MAD), lesion Dice (Les-Dice), and lesion-neighborhood layer Dice (N-Dice). We fix quality-control thresholds before test evaluation. Tables~4 and~11 of the technical supplement give their sources and candidate-filtering results. Downstream experiments are repeated with 3 fixed random seeds, and we report the mean and standard deviation across independent training runs.

\subsection{Structural Validity}
Table~\ref{tab:validity} evaluates lesion-specific synthesis methods for which a generated lesion instance
and its corresponding layer \mbox{structure} can be identified; appearance- and feature-space augmentations are
evaluated through downstream segmentation. RetinaMorph, Copy-Paste, and LesionMix all achieve zero BOVR. Copy-Paste and LesionMix retain the original host boundaries and have the lowest LPC scores on both datasets. GeoGAN and RetiDiff achieve higher LPC than these two methods, with higher TDD and nonzero BOVR. RetinaMorph combines zero BOVR with the lowest TDD and highest LPC on both datasets. On Aier-AMD, its LPC reaches 0.9667, compared with 0.5750 for GeoGAN.

\subsection{Downstream Utility}
RetinaMorph achieves the best mean performance on all four segmentation metrics across both datasets (Table~\ref{tab:downstream}). Compared with Standard Aug., Les-Dice increases by 9.74 percentage points on DukeDME and 23.68 points on Aier-AMD. The gains also extend to layer segmentation and boundary localization.

Among the baselines in Table~\ref{tab:downstream}, GeoGAN achieves the highest mean Les-Dice and N-Dice on both datasets. RetinaMorph improves Les-Dice over GeoGAN by 3.00 percentage points on DukeDME and 1.53 points on Aier-AMD. It also achieves the highest N-Dice. Compared with the strongest baseline for boundary localization on each dataset, RetinaMorph reduces MAD by 0.92 pixels on DukeDME and 0.73 pixels on Aier-AMD.

\begin{figure*}[t]
\centering
\includegraphics[width=\textwidth]{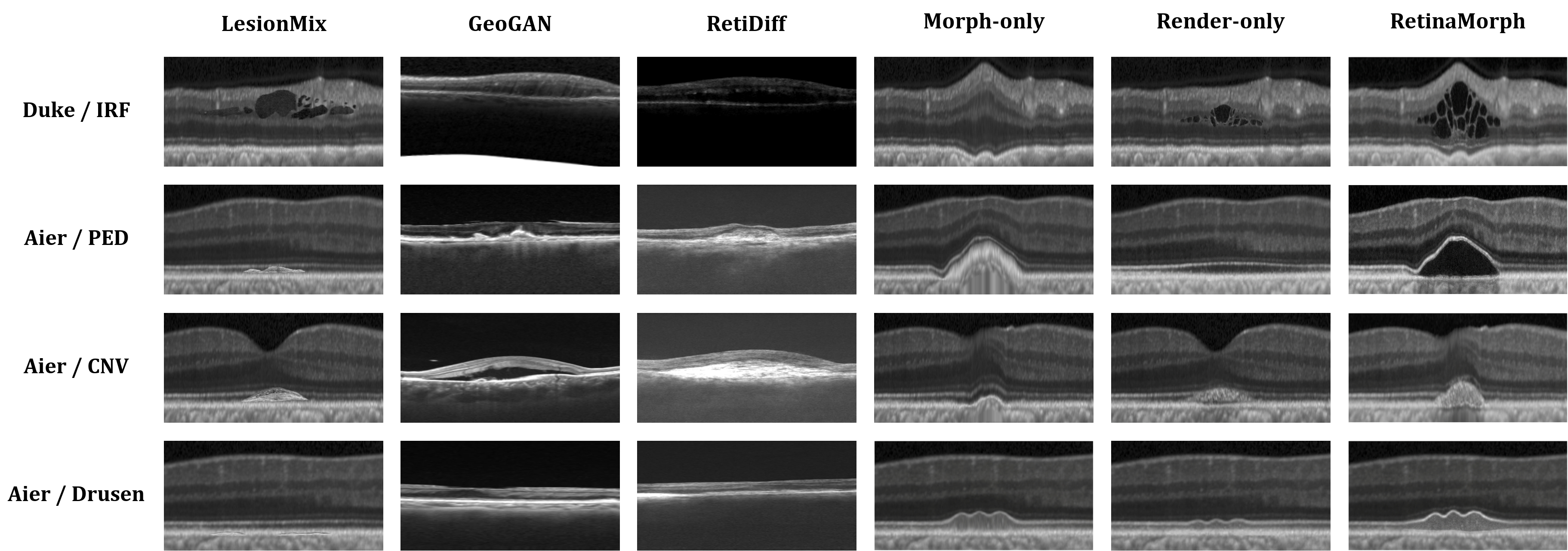}
\caption{Qualitative comparison of six augmentation methods for intraretinal fluid (IRF) on DukeDME and for pigment epithelial detachment (PED), choroidal neovascularization (CNV), and drusen on Aier-AMD.}
\label{fig:qualitative}
\end{figure*}

\begin{table*}[t]
\centering
\normalsize
\setlength{\tabcolsep}{3pt}
\renewcommand{\arraystretch}{1.39}
\begin{tabular*}{\textwidth}{@{\extracolsep{\fill}}lccccc@{}}
\toprule
Configuration & Resp. err. (px)$\downarrow$ & Norm. resp. err.$\downarrow$ & TVR$\downarrow$ & L-Dice$\uparrow$ & Les-Dice$\uparrow$ \\
\midrule
Render-only & -- & -- & 0.000000 & 0.8291 $\pm$ 0.0047 & 0.5598 $\pm$ 0.0464 \\
Morph-only & -- & -- & 0.000000 & 0.8471 $\pm$ 0.0054 & 0.6277 $\pm$ 0.0127 \\
Class-mean response & 9.9003 $\pm$ 0.9725 & 0.1155 $\pm$ 0.0104 & 0.000000 & 0.8316 $\pm$ 0.0078 & 0.5904 $\pm$ 0.0749 \\
w/o response-basis gate & 7.4821 $\pm$ 0.6214 & 0.0872 $\pm$ 0.0074 & 0.000000 & 0.8272 $\pm$ 0.0108 & 0.5624 $\pm$ 0.0721 \\
w/o boundary gate & 8.7645 $\pm$ 0.7392 & 0.1021 $\pm$ 0.0088 & 0.000000 & 0.8413 $\pm$ 0.0136 & 0.6067 $\pm$ 0.0422 \\
w/o lesion--layer context & 6.8734 $\pm$ 0.5127 & 0.0801 $\pm$ 0.0061 & 0.000000 & 0.8216 $\pm$ 0.0082 & 0.5744 $\pm$ 0.0567 \\
w/o feasibility projection & 5.9085 $\pm$ 0.1834 & 0.0690 $\pm$ 0.0022 & 0.000185 & 0.8409 $\pm$ 0.0145 & 0.5511 $\pm$ 0.1236 \\
w/o lesion-mask reconstruction & 6.1632 $\pm$ 0.5290 & 0.0718 $\pm$ 0.0062 & 0.000000 & 0.8379 $\pm$ 0.0049 & 0.5874 $\pm$ 0.0587 \\
\textbf{Full RetinaMorph} & 6.1632 $\pm$ 0.5290 & 0.0718 $\pm$ 0.0062 & 0.000000 & \textbf{0.8567 $\pm$ 0.0027} & \textbf{0.6571 $\pm$ 0.0218} \\
\bottomrule
\end{tabular*}
\caption{DukeDME ablations. Structural ablations use a fixed predictor checkpoint. We measure response error after projection for the full model. We report mean $\pm$ SD across generator-validation cases for response errors and across three training seeds for Dice.}
\label{tab:ablation}
\end{table*}

\subsection{Qualitative Comparison}
Figure~\ref{fig:qualitative} compares six methods across four lesion classes. Morph-only changes layer geometry. Render-only adds lesion appearance to the original layers. RetinaMorph combines both. In the IRF example, the retinal layers bend around the lesion.

\subsection{Ablation Study}
On DukeDME, the full model outperforms both single-stage variants (Table~\ref{tab:ablation}). It gains 2.76 percentage points in L-Dice and 9.73 in Les-Dice over Render-only. The gains over Morph-only are 0.96 and 2.94 points, respectively. The class-mean response yields the largest response error (9.90\,px). Removing lesion--layer context causes the largest drop in L-Dice (3.51 percentage points). The boundary gate limits drift at inactive interfaces, lowering error from 8.76 to 6.16\,px. The response-basis gate selects modes based on the lesion--layer context. Removing it lowers Les-Dice by 9.47 points, the largest drop among response-prediction ablations.

Feasibility projection eliminates the observed thickness violations and improves Les-Dice by 10.60 percentage points and L-Dice by 1.58 points. These results highlight the importance of enforcing anatomical constraints on the predicted deformation. Lesion-mask reconstruction improves Les-Dice by 6.97 percentage points and L-Dice by 1.88 points while leaving the boundary response unchanged. This result highlights the value of adapting the lesion mask to the generated anatomy. The supplement reports class-wise ablations on Aier-AMD (Table~12), patient-paired comparisons with two segmentation backbones (Table~13), and RVO-ME results after response recalibration (Table~16).

\section{Conclusion}
We presented RetinaMorph, a structure-first framework that couples lesion-induced anatomy with matched local
OCT rendering. On DukeDME and Aier-AMD, RetinaMorph achieved the lowest thickness-distribution distance and the best mean scores on all four segmentation metrics among the methods compared. We observed no boundary-order violations in the evaluated RetinaMorph samples. These findings support modeling layer deformation before rendering lesion appearance in retinal OCT. Extending response modeling from individual
B-scans to volumes remains future work.

\section*{Acknowledgments}
This work was supported in part by the National Natural Science Foundation of China under Grants 62576258 and 62176190.

\bibliography{retinamorph}
\end{document}


\maketitle
\pagestyle{plain}
\thispagestyle{plain}

\section{Overview}

We describe how RetinaMorph estimates a lesion-excluded reference, calibrates
the displacements of multiple retinal boundaries, and renders a local OCT
appearance consistent with the resulting anatomy. The renderer controls in
Tables~\ref{tab:renderer_structure_inputs} and~\ref{tab:renderer_localization}
separate anatomical conditioning from preservation of the carrier.
Tables~\ref{tab:related_methods}--\ref{tab:rvo_transfer} evaluate response
calibration, candidate selection, downstream segmentation, and transfer.

\section{Data Roles and Boundary Protocols}

\subsection{Role of Each Dataset}

The four datasets provide different forms of supervision. HCMS contains normal
OCT B-scans with complete layer boundaries. It is used to train the
boundary-completion model and to provide lesion-free carrier images. RETOUCH
provides real IRF and PED masks together with their local OCT appearance. These
samples supply lesion shapes, reconstruction targets, and same-class appearance
references, but they are not used to measure lesion-induced boundary
displacement.

DukeDME and Aier-AMD contain lesion masks and complete boundaries in
lesion-containing scans. Their calibration partitions are used to measure how
real lesions displace several retinal boundaries together. DukeDME is treated
as an IRF-only branch. For Aier-AMD, we focus on Drusen, PED, and CNV. The two branches
are kept separate because their annotations contain different numbers of
boundaries and use different boundary definitions.

\subsection{Ordered Boundary Spaces}

Table~\ref{tab:boundary_protocols} lists the ordered boundaries used in each
branch. The selected HCMS indices specify how a healthy HCMS carrier is mapped
to the corresponding target annotation protocol. The order of the selected
boundaries is preserved.

\begin{table*}[t]
\centering

\small
\setlength{\tabcolsep}{5pt}
\renewcommand{\arraystretch}{1.10}
\begin{tabularx}{\textwidth}{@{}lclL@{}}
\toprule
Branch & $K$ & Selected HCMS indices & Ordered boundary names \\
\midrule
DukeDME
& 8
& $[0,1,2,3,4,6,7,8]$
& ILM; RNFL--GCL; IPL--INL; INL--OPL; OPL--ONL; IS--OS;
  OS--RPE; BM. \\
Aier-AMD
& 6
& $[0,2,4,5,7,8]$
& ILM; IPL--INL; OPL--ONL; ELM; OS--RPE; BM. \\
\bottomrule
\end{tabularx}
\caption{Ordered boundary protocols used by the two synthesis branches. HCMS
indices refer to the original nine-boundary HCMS annotation and are zero-based.}
\label{tab:boundary_protocols}
\end{table*}

We denote the ordered boundaries of one B-scan by
$B\in\mathbb{R}^{K\times W}$, where each column corresponds to one A-scan and
each value is a vertical pixel coordinate. Structure generation is performed on
a $128\times1024$ retinal grid. The local renderer uses a lesion-centered crop
resized to $256\times512$.

\section{Lesion-Excluded Boundary Completion}

\subsection{Flattening Without Using the Lesion Region}

Global retinal curvature varies between B-scans. Measuring a local lesion
response directly in native coordinates would mix this global curvature with
the displacement caused by the lesion. We therefore flatten every calibration
case and every healthy carrier before completing or comparing boundaries.

The OS--RPE boundary is used as the flattening reference. Its zero-based index after branch mapping
is 6 in the DukeDME branch and 4 in the Aier-AMD branch. Columns occupied by the lesion are
excluded from estimation of the reference curve. The excluded interval is
extended on both sides so that the reference is not fitted to the immediate
lesion margin. Missing reference values are filled from the visible parts of
the curve and the result is smoothed across A-scans.

Let $r(x)$ be the completed reference curve and let $a$ be its median over the
visible columns. The forward and inverse coordinate transforms are
\begin{equation}
 y^{\mathrm{flat}}
 =y^{\mathrm{native}}+a-r(x),
 \qquad
 y^{\mathrm{native}}
 =y^{\mathrm{flat}}+r(x)-a.
 \label{eq:flatten_transform}
\end{equation}
The same transform is applied to the OCT image, all boundaries, and the lesion
mask. Boundaries use the analytic coordinate change in
Eq.~\ref{eq:flatten_transform}; OCT intensity values use bilinear sampling; and
binary masks use nearest-neighbor sampling. The inverse transform restores the
native retinal curvature after local rendering.

\subsection{Shared Monotonic Completion Field}

After flattening, boundary coordinates are normalized using the visible
retinal position and thickness of the current scan. This removes differences in
overall retinal position and scale while preserving the relative ordering of
the boundaries.

The completion network receives the visible boundary coordinates, a visibility
indicator, and the visible thicknesses between adjacent boundaries. Coordinates
inside the hidden interval are not provided to the network. A one-dimensional
encoder processes the visible context across A-scans. The decoder
predicts a positive density on a 128-row vertical grid:
\begin{equation}
 \rho_{\phi}(x,y)
 =\operatorname{softplus}\!\left(\rho_{\mathrm{raw}}(x,y)\right)+10^{-4}.
 \label{eq:positive_density}
\end{equation}
We normalize cumulative density within each A-scan:
\begin{equation}
F_\phi(x,y)=
\frac{\sum_{q=1}^{y}\rho_\phi(x,q)}
     {\sum_{q=1}^{H_f-1}\rho_\phi(x,q)},
\qquad H_f=128.
 \label{eq:monotonic_field}
\end{equation}
At $y=0$ the numerator is an empty sum. Since $\rho_\phi>0$, the field increases strictly from 0 to 1. We decode the $K$ boundaries at the ordered levels
\begin{equation}
 \tau_k=\frac{k}{K+1},\qquad k=1,\ldots,K.
 \label{eq:fixed_levels}
\end{equation}
This shared field is the reason the completed boundaries cannot cross. The
network predicts one ordered coordinate system and reads all boundaries from
that system, rather than completing each boundary independently.

\subsection{Masking and Completion Objective}

The completion model is trained on normal HCMS boundaries. During training, one
continuous horizontal interval is hidden. The hidden interval sometimes covers
all boundaries and sometimes only a contiguous subset. The first case teaches
the model to bridge a region with no directly observed boundary; the second
teaches it to use neighboring visible boundaries when only part of the layer
system is missing.

The training objective is
\begin{equation}
\begin{aligned}
\mathcal{L}_{\mathrm{comp}}={}&
\mathcal{L}_{\mathrm{field}}
+2\mathcal{L}_{\mathrm{bnd}}
+2\mathcal{L}_{\mathrm{hidden}}
\\
&+0.5\mathcal{L}_{\mathrm{visible}}+0.5\mathcal{L}_{\mathrm{thick}}
+0.2\mathcal{L}_{\mathrm{min}}
\\ &+0.2\mathcal{L}_{\mathrm{dir}}
+0.05\mathcal{L}_{\mathrm{smooth}}.
\end{aligned}
\label{eq:completion_loss}
\end{equation}
Here, $\mathcal{L}_{\mathrm{field}}$ supervises the cumulative field,
$\mathcal{L}_{\mathrm{bnd}}$ supervises all decoded boundaries,
$\mathcal{L}_{\mathrm{hidden}}$ gives additional weight to the hidden interval,
and $\mathcal{L}_{\mathrm{visible}}$ discourages movement of reliable visible
coordinates. The remaining terms supervise adjacent-layer thickness, penalize
very small gaps, preserve the local boundary direction, and suppress isolated
horizontal oscillations.

The model is trained for 120 epochs with batch size 8 and AdamW learning rate
$10^{-4}$. The selected checkpoint is the one with the lowest boundary error in
the hidden validation intervals.

\subsection{Counterfactual Baseline for a Lesion Scan}

For a lesion-containing calibration case, the lesion interval is hidden and the
completion model predicts the missing boundaries. Eight stochastic predictions
are averaged. Their variation provides an uncertainty estimate. Outside the
hidden interval, the observed boundaries are restored exactly. The completion
model therefore changes only the region where the lesion prevents direct
observation of a lesion-excluded structure.

A completed case is retained only when the boundaries are ordered and the
prediction is sufficiently stable. The acceptance score combines uncertainty
inside the hidden interval with the mismatch where the completed segment joins
the visible boundaries. The same score is used as the weight of the case when
the class-specific response representation is fitted.

The completed boundaries provide an estimated lesion-free reference for measuring lesion-associated displacement.

\section{Calibration and Prediction of Lesion-Induced Boundary Displacement}

\subsection{Boundary Responses in Calibration Scans}

For calibration case $i$ of lesion class $c$, the displacement of boundary $k$
is
\begin{equation}
 R^c_{i,k}(x)=B^{\mathrm{obs}}_{i,k}(x)-B^{0}_{i,k}(x),
 \label{eq:pixel_response}
\end{equation}
where $B^{\mathrm{obs}}$ is the annotated lesion-affected boundary and $B^0$ is
the lesion-excluded baseline. A positive displacement means that the observed
boundary lies lower in the image than its baseline at the same A-scan.

The response is cropped around the lesion. At each A-scan, all boundary
displacements are divided by the local retinal thickness of the estimated baseline. The crop is then
resized to a canonical width of 128. This alignment removes the absolute lesion
position and retinal scale while retaining the coordinated displacement of all
boundaries.

For each lesion class, the aligned responses are represented by weighted
singular value decomposition:
\begin{equation}
 D^c_i\approx \mu_c+\sum_{r=1}^{R_c}z_{i,r}U_{c,r},
 \label{eq:response_svd}
\end{equation}
where $\mu_c$ is the mean response, $U_{c,r}$ is the $r$th response mode, and
$z_{i,r}$ is the coefficient of case $i$. The completion confidence is used as
the weight of each calibration case. The retained rank is 3 for DukeDME and 2
for Aier-AMD. The calibration cases also define empirical ranges for response
coefficients, displacement magnitude, boundary activity, and changes in layer
thickness. These ranges are later used to reject responses that are not
represented by the calibration scans.

\subsection{Lesion--Layer Information Given to the Predictor}

The predictor receives the healthy carrier boundaries, a temporarily placed
lesion mask, and the lesion class. From these inputs it computes the local layer
thicknesses, the vertical position and height of the lesion, the distance from
the lesion to each boundary, boundary contact indicators, and the fraction of
lesion pixels lying in each layer. These measurements describe how the selected
lesion is positioned relative to the receiving retinal layers.

A one-dimensional network processes the measurements across A-scans
and combines them with a summary of the complete lesion--layer arrangement. It
predicts five quantities: the response coefficients $z_r$, one weight
$\beta_r$ for each response mode, one overall amplitude $\alpha$, one horizontal
range scale $s$, and one activity weight $a_k$ for each boundary. If the lesion
mask is empty, the predicted response is set to zero.

\subsection{Decoding the Predicted Response}

The normalized response selected by the predictor is
\begin{equation}
 \bar D_k(u)=\mu_{c,k}(u)
 +\sum_{r=1}^{R_c}\beta_r z_r U_{c,r,k}(u).
 \label{eq:canonical_predicted_response}
\end{equation}
Let $x_c$ and $w_{\ell}$ be the center and width of the placed lesion. The
relative horizontal coordinate is
\begin{equation}
 u(x)=\frac{x-x_c}{\max(0.5w_{\ell}s,2)}.
 \label{eq:relative_coordinate}
\end{equation}
The minimum half-width is two pixels on the current grid. We sample the canonical response at this coordinate and apply a cosine window:
\begin{equation}
 \omega(u)=
 \begin{cases}
 \frac{1}{2}\left[1+\cos(\pi u)\right], & |u|\leq1,\\
 0, & |u|>1.
 \end{cases}
 \label{eq:cosine_window}
\end{equation}
The window makes the displacement return smoothly to zero at the edge of its
predicted horizontal range. The response is converted back to pixel units with
the carrier retinal thickness and is modulated by the overall amplitude and the
per-boundary activity weights:
\begin{equation}
 \widehat R_k(x)
 =T^{n}(x)\,\alpha\,a_k\,
 \omega\!\left(u(x)\right)\bar D_k\!\left(u(x)\right).
 \label{eq:decoded_response}
\end{equation}

\subsection{Predictor Training}

The target is the displacement estimated in Eq.~(\ref{eq:pixel_response}). The loss
supervises boundary displacement inside the affected region, adjacent-layer
thickness, unchanged boundaries outside the affected region, response
smoothness, the low-rank coefficients, and the mode and boundary weights. Training also includes normal HCMS scans with empty lesion masks.

The predictor is trained for 100 epochs with AdamW learning rate $10^{-4}$.
Gradient clipping is applied at 1.0. The branch-specific response ranges and
structural settings used during generation are listed in
Table~\ref{tab:structural_settings}.

\section{Feasible Target Anatomy and Final Lesion Mask}

\subsection{Boundary Correction}

The raw target boundaries are obtained by adding the predicted response to the
carrier boundaries. A deterministic correction then enforces the anatomical
constraints used by the method. Adjacent-layer thicknesses are limited to their
configured ranges. The boundaries are rebuilt by cumulative addition of the
corrected thicknesses, which restores their order. The displacement is smoothed
across A-scans and multiplied by a soft support window so that it
returns gradually to zero outside the lesion neighborhood. The thickness and
order checks are applied again after smoothing.

This correction does not choose the response mode, amplitude, or affected
boundaries. Those quantities come from the predictor. Its role is to repair
small residual violations before the result is used as a target anatomy.

\begin{table*}[t]
\centering

\small
\setlength{\tabcolsep}{5pt}
\renewcommand{\arraystretch}{1.10}
\begin{tabularx}{\textwidth}{@{}lYY@{}}
\toprule
Setting & DukeDME & Aier-AMD \\
\midrule
Number of boundaries $K$ & 8 & 6 \\
Response rank & 3 & 2 \\
Response amplitude range & $[0.35,1.35]$ & $[0.35,1.30]$ \\
Horizontal range scale & $[0.85,1.60]$ & $[0.90,1.65]$ \\
Minimum adjacent-layer thickness
& $[2,4,2,3,8,2,4]$
& $[2,3,5,2,3]$ \\
Maximum adjacent-layer thickness
& $[42,32,16,22,36,14,20]$
& $[46,42,38,18,20]$ \\
Projection smoothing width & 7 & 7 \\
Projection transition margin & 16 & 16 \\
Warp expansion threshold & 1.25 & 1.20 \\
Warp compression threshold & 0.70 & 0.70 \\
\bottomrule
\end{tabularx}
\caption{Branch-specific structural settings on the $128\times1024$ reference
grid. Thickness values are pixels in this grid.}
\label{tab:structural_settings}
\end{table*}

\subsection{Class-Compatible Placement and Mask Reconstruction}

A source lesion is first placed temporarily inside a class-compatible layer
interval. This temporary mask is used to describe the lesion--layer context for
response prediction. After the final target boundaries have been produced, the
lesion mask is constructed again inside the generated anatomy. In
Eqs.~\eqref{eq:lesion_center} and~\eqref{eq:lesion_height}, we index the target
boundaries from zero, following the class intervals in Table~\ref{tab:host_intervals}.

\begin{table}[t]
\centering

\small
\setlength{\tabcolsep}{5pt}
\renewcommand{\arraystretch}{1.08}
\begin{tabular}{lcc}
\toprule
Branch & Lesion class & Host interval $(p_c,q_c)$ \\
\midrule
DukeDME & IRF & $(0,5)$ \\
Aier-AMD & Drusen & $(4,5)$ \\
Aier-AMD & PED & $(4,5)$ \\
Aier-AMD & CNV & $(3,5)$ \\
\bottomrule
\end{tabular}
\caption{Class-compatible host intervals. Boundary indices are zero-based.}
\label{tab:host_intervals}
\end{table}

Let $B^e_{p_c}(x)$ and $B^e_{q_c}(x)$ be the upper and lower boundaries of the
selected interval. A vertical center fraction $c_h$ and height fraction $h_h$
define the target lesion extent:
\begin{equation}
 y_c(x)=B^e_{p_c}(x)+c_h
 \left[B^e_{q_c}(x)-B^e_{p_c}(x)\right],
 \label{eq:lesion_center}
\end{equation}
\begin{equation}
 h_{\ell}(x)=h_h
 \left[B^e_{q_c}(x)-B^e_{p_c}(x)\right].
 \label{eq:lesion_height}
\end{equation}
The cropped source mask is sampled between the corresponding upper and lower
lesion coordinates. The final mask therefore follows the generated boundaries
rather than retaining the absolute vertical position of the source lesion.

\subsection{Candidate Acceptance}

Candidate checks are performed after the target anatomy is constructed and again
after the OCT image is rendered. Structural checks verify boundary order,
adjacent-layer thickness, image bounds, smoothness, localization of the response,
and placement of the lesion inside its class-compatible interval. Calibration
checks compare the predicted low-rank coefficients, displacement magnitude, and
thickness changes with the ranges measured from calibration scans.

The fixed tolerances in Table~\ref{tab:acceptance_thresholds} are applied before
resizing the accepted scan. Structural displacements are measured on the
$128\times1024$ host grid. The structural check expands the lesion columns by
32 columns on each side. First and second differences are taken between
successive A-scans. The projection ratio divides the mean absolute correction
by the mean absolute proposed displacement, averaged over all boundaries and
columns, with a denominator floor of $10^{-6}$.

After rendering and blending, we evaluate intensities in $[0,1]$ on the native carrier grid. For image QC, we compare the rendered OCT with the aligned carrier. We measure outside-region MAE beyond a $9\times9$ dilation of the lesion mask and saturation increase within the dilated region. At the leftmost and rightmost columns of the original lesion mask, we average the absolute residual jump over image height and retain the larger value. Table~\ref{tab:candidate_filtering} examines individual cutoffs on a fixed candidate pool.

\begin{table*}[t]
\centering
\small
\setlength{\tabcolsep}{4pt}
\renewcommand{\arraystretch}{1.09}
\begin{tabularx}{\textwidth}{@{}p{0.37\textwidth}cL@{}}
\toprule
Check & Limit & Basis for the tolerance \\
\midrule
Displacement outside expanded lesion columns & 2.0 px & Locality constraint on residual motion outside the expanded column interval. \\
Maximum first horizontal difference & 4.0 px & First differences of real calibration responses. \\
Maximum second horizontal difference & 2.5 px & Second differences of real calibration responses. \\
Projection correction / proposed response & 1.0 & Fixed upper bound on relative anatomical correction. \\
Largest standardized response coefficient & 4.0 & Class-specific calibration scale and a fixed extrapolation limit. \\
MAE outside the dilated lesion mask & 0.03 & Outside-region residuals in real OCT reconstruction. \\
Residual jump at lesion-mask edges & 0.08 & Edge residuals under the same reconstruction pipeline. \\
Saturation increase inside the dilated lesion mask & 0.10 & Fixed limit on added saturation, checked on reconstruction and validation outputs. \\
\bottomrule
\end{tabularx}
\caption{Fixed upper bounds used in candidate quality control (QC). Real
calibration responses and real OCT reconstructions provide reference scales
for the structural and image checks, respectively.}
\label{tab:acceptance_thresholds}
\end{table*}

\section{Geometry Alignment and Local Rendering}

\subsection{Layer-Wise Texture Alignment}

The target boundaries specify the new geometry, while the healthy carrier
provides the normal OCT texture. We align this texture with the target
boundaries by warping each layer separately. For a target pixel $y^e$ between target
boundaries $B^e_k(x)$ and $B^e_{k+1}(x)$, the corresponding source coordinate is
\begin{equation}
 y^n=B^n_k(x)+
 \frac{y^e-B^e_k(x)}{B^e_{k+1}(x)-B^e_k(x)}
 \left[B^n_{k+1}(x)-B^n_k(x)\right].
 \label{eq:layer_warp}
\end{equation}
This mapping preserves the relative depth of the pixel inside its retinal layer.
Bilinear sampling of the healthy OCT at $y^n$ produces the structure-aligned
carrier $X^{\mathrm{car}}$.

The method also identifies locations where the warp cannot provide reliable
content. A pixel is marked unreliable when its source coordinate is invalid or
when the target layer expands beyond the branch-specific expansion threshold in
Table~\ref{tab:structural_settings}. Within the target layer compartment, we combine unreliable warp pixels with the anatomy-aligned lesion mask to form the editable support.

\subsection{Conditions Given to the Renderer}

The renderer receives the structure-aligned carrier, the editable mask, the
lesion class, an explicit image of the generated structure, and a real
same-class lesion reference. The structure image has three channels. Two
channels describe the pixel position relative to the upper and lower boundaries
of the class-compatible host interval. The third channel encodes the change in host-interval thickness weighted by warp confidence. A target-to-source thickness ratio below 0.70 lowers confidence in both branches. Expansion beyond the branch-specific threshold marks pixels for editing.

The OCT crop and structure image are encoded by a frozen VAE. The latent U-Net
receives the noisy target latent, carrier latent, structure latent, and editable
mask. A mask-aware reference encoder extracts a 768-dimensional token from the
same-class reference while suppressing its surrounding background. We add the lesion-class embedding to the projected reference token and pass the sum to the U-Net through cross-attention. During training, we drop this condition with probability 0.1.

The VAE and latent U-Net are initialized from Stable Diffusion v1.5. The VAE
remains frozen. The U-Net input is expanded to accept the three four-channel
latent groups and the one-channel editable mask. This gives 13 input channels in
total.

\subsection{Local Reconstruction and Preservation Losses}

We downsample the binary editable mask to obtain the latent mask $m$. Dilation and smoothing produce a full-resolution blending mask $\widetilde m$. Its downsampled version $m_{\mathrm{loss}}$ weights the diffusion loss by $0.03+0.97m_{\mathrm{loss}}$.

Let $X$ denote the reconstruction target and $X^{\mathrm{car}}$ the aligned carrier. We blend the decoded prediction with $X^{\mathrm{car}}$ using $\widetilde m$ to obtain $\widehat X$. The local reconstruction loss is
\begin{equation}
\mathcal{L}_{\mathrm{roi}}
=
\frac{
\left\|(\widehat X-X)\odot\widetilde m\right\|_1
}{
\left\|\widetilde m\right\|_1
}.
\label{eq:roi_loss}
\end{equation}
Blending preserves the aligned carrier exactly wherever \mbox{$\widetilde m=0$}. The preservation loss penalizes intensity deviations from the carrier where $0<\widetilde m<1$.
\begin{equation}
\mathcal{L}_{\mathrm{keep}}
=
\frac{
\left\|(\widehat X-X^{\mathrm{car}})\odot(1-\widetilde m)\right\|_1
}{
\left\|1-\widetilde m\right\|_1
}.
\label{eq:keep_loss}
\end{equation}
The edge loss encourages agreement between the image gradients of the blended prediction and the reconstruction target within the transition band $\Omega_{\mathrm{edge}}=\{(x,y)\mid {0.05<\widetilde m(x,y)<0.95}\}$.
\begin{equation}
\mathcal{L}_{\mathrm{edge}}
=
\frac{1}{2}\sum_{d\in\{x,y\}}
\mathcal{L}_1\!\left(
\nabla_d\widehat X,
\nabla_d X;
\Omega_{\mathrm{edge}}
\right).
\label{eq:edge_loss}
\end{equation}
We clamp each mask-weight denominator to a minimum of one. The complete renderer objective is
\begin{equation}
\mathcal{L}_{\mathrm{render}}
=
\mathcal{L}_{\mathrm{diff}}
+\mathcal{L}_{\mathrm{roi}}
+5\mathcal{L}_{\mathrm{keep}}
+0.5\mathcal{L}_{\mathrm{edge}}.
\label{eq:renderer_loss}
\end{equation}

\subsection{Renderer Training and Sampling}

Renderer training has three stages. Appearance adaptation first teaches the
network to reconstruct real lesion appearance from an erased local region and a
same-class reference. For structure adaptation, we warp the lesion-erased scan to its estimated baseline and back to its observed boundaries before reconstructing the original scan.
Joint consolidation alternates these two forms of supervision at lower learning
rates.

\begin{table}[t]
\centering

\small
\setlength{\tabcolsep}{3pt}
\renewcommand{\arraystretch}{1.08}
\begin{tabular}{@{}lcccc@{}}
\toprule
Stage & Epochs & Batch & \shortstack{U-Net\\LR} & \shortstack{Condition\\LR} \\
\midrule
Appearance
& 30 & 1 & $10^{-5}$ & $5\times10^{-5}$ \\
Structure
& 80 & 1 & $3\times10^{-6}$ & $2\times10^{-5}$ \\
Joint
& 15 & 1 & $10^{-6}$ & $5\times10^{-6}$ \\
\bottomrule
\end{tabular}
\caption{Training schedule of the local renderer. Condition parameters include
the reference encoder, reference projection, and lesion-class embedding.}
\label{tab:renderer_training_schedule}
\end{table}

After each of 15 DDIM steps, we restore the carrier latent at the same noise level outside $m$. We blend the decoded crop with the aligned carrier at full resolution, preserving it wherever $\widetilde m=0$.

\section{Evaluation Metrics for the Main Paper}
In Table~1, BOVR is the fraction of nonpositive gaps among all adjacent boundary pairs across columns and scans. For TDD, we divide each layer thickness by the local retinal thickness. We sample all layers in lesion-bearing columns of real scans. We estimate the one-dimensional Wasserstein distance between real and generated distributions by averaging absolute differences between corresponding quantiles.

For each method and dataset, we pool generated lesion pixels across scans. Layer-relative placement compliance (LPC) is the fraction whose relative retinal depth falls between the 1st and 99th percentiles for their class in the calibration data, inclusive.

For N-Dice in Table~2, we dilate the union of ground-truth lesion masks by 16 pixels with a $33\times33$ square kernel. We pool pixel counts within these neighborhoods across the test set for each layer label (1--7 on DukeDME, 1--6 on Aier-AMD). We average Dice over these labels when present in the reference neighborhoods, excluding background and lesion classes.

In Table~3, response MAE averages absolute displacement errors over all boundaries and affected columns per validation case. For normalized error, we first divide by local baseline retinal thickness, floored at one pixel. TVR is the fraction of adjacent gaps below one pixel per case. We average these metrics across cases.

\section{Controlled Study of Renderer Inputs and Preservation}

\subsection{Evaluation Protocol}
Tables~\ref{tab:renderer_structure_inputs}(a) and~\ref{tab:renderer_localization}(a) use one checkpoint per branch. We fix the targets (four DukeDME and nine Aier-AMD scans), lesion classes, and diffusion noise. In Table~\ref{tab:renderer_structure_inputs}(a), we vary anatomical inputs during sampling. All three settings retain the class embedding and omit instance references, latent restoration, and final blending. ROI SSIM compares the reconstruction with the held-out scan over the editable region and its transition band. We weight each pixel by the larger of the binary editable mask and its $9\times9$ local mean.

In Table~\ref{tab:renderer_localization}(a), we vary restoration. We average scores over four fixed same-class references per target, then report the mean and standard deviation across targets. Outside MAE measures deviation from the aligned carrier outside a $9\times9$ dilation of the editable mask in the crop. Seam is the larger mean residual jump at the two lateral edges of the original editable mask. Ref.-switch Outside averages pairwise outside MAEs across references.

\subsection{Geometric Transport and Explicit Structure}
Providing the aligned carrier improves local reconstruction on both datasets. Adding explicit target structure further increases ROI SSIM from 0.1437 to 0.1817 on DukeDME and from 0.3180 to 0.3842 on Aier-AMD (Table~\ref{tab:renderer_structure_inputs}(a)).

In Table~\ref{tab:renderer_structure_inputs}(b), we fine-tune each full renderer separately without instance references, retaining the class embedding.

\begin{table}[!htb]
\centering
\small
\setlength{\tabcolsep}{2pt}
\renewcommand{\arraystretch}{1.1}
\begin{tabularx}{\columnwidth}{@{}Lcc@{}}
\toprule
Configuration & DukeDME & Aier-AMD \\
\midrule
\multicolumn{3}{@{}l}{\textit{(a) Effect of anatomical inputs}}\\
Editable mask + class & $0.0241\pm0.1074$ & $0.1246\pm0.1764$ \\
+ aligned carrier & $0.1437\pm0.1417$ & $0.3180\pm0.1820$ \\
+ explicit structure & $\mathbf{0.1817\pm0.1691}$ & $\mathbf{0.3842\pm0.1508}$ \\
\midrule
\multicolumn{3}{@{}l}{\textit{(b) Separately fine-tuned renderer}}\\
Without instance reference & $0.1578\pm0.1004$ & $0.3560\pm0.1771$ \\
\bottomrule
\end{tabularx}
\caption{Local OCT reconstruction. (a) ROI SSIM as anatomical inputs are added at sampling time. (b) SSIM within the lesion mask on the native image grid.}
\label{tab:renderer_structure_inputs}
\end{table}

\onecolumn
\subsection{Outside-Support Restoration}
At each denoising step the full renderer restores the carrier latent outside
the editable support. It also blends the decoded crop with the aligned
carrier at full resolution. With restoration, mean outside MAE falls from 0.2332 to 0.0012 on DukeDME and from 0.1853 to 0.0013 on Aier-AMD (Table~\ref{tab:renderer_localization}(a)). The full renderer also reduces seam error and limits changes in surrounding tissue when the appearance reference varies. Table~\ref{tab:renderer_localization}(b) reports whole-image diffusion separately.

\begin{table}[!ht]
\centering
\small
\setlength{\tabcolsep}{6pt}
\renewcommand{\arraystretch}{1.12}
\begin{tabular*}{\textwidth}{@{\extracolsep{\fill}}llccc@{}}
\toprule
Branch & Configuration & Outside MAE $\downarrow$ & Seam $\downarrow$ & Ref.-switch Outside $\downarrow$ \\
\midrule
\multicolumn{5}{@{}l}{\textit{(a) Local rendering, fixed checkpoint and targets}}\\
DukeDME & Without restoration & $0.2332\pm0.0530$ & $0.02972\pm0.00810$ & $0.004984\pm0.003729$ \\
($n=4$) & Full local renderer & $\mathbf{0.0012\pm0.0004}$ & $\mathbf{0.01445\pm0.00680}$ & $\mathbf{0.000063\pm0.000028}$ \\
Aier-AMD & Without restoration & $0.1853\pm0.0281$ & $0.02919\pm0.00374$ & $0.000579\pm0.000397$ \\
($n=9$) & Full local renderer & $\mathbf{0.0013\pm0.0008}$ & $\mathbf{0.01327\pm0.00602}$ & $\mathbf{0.000008\pm0.000005}$ \\
\midrule
\multicolumn{5}{@{}l}{\textit{(b) Whole-image diffusion}}\\
DukeDME & Whole-image diffusion & $0.0787\pm0.0624$ & --- & --- \\
Aier-AMD & Whole-image diffusion & $0.0692\pm0.0110$ & --- & --- \\
\bottomrule
\end{tabular*}
\caption{Preservation during rendering. In (a), standard deviations are across targets after averaging scores over references. In (b), we fine-tune whole-image diffusion separately and measure MAE against the held-out scan outside the region obtained by 16 iterations of binary dilation of the lesion mask on the native grid. Dashes indicate unreported metrics.}
\label{tab:renderer_localization}
\end{table}

\section{Use as Offline Augmentation}
An accepted scan supplies an aligned training triplet consisting of the
synthetic OCT image $X^e$, layer labels $Y^e$ rasterized from the generated
boundaries, and the lesion mask $M^e$. For downstream training, we overlay the lesion class on the layer labels within the lesion mask to form a single target map. We train the segmenter on synthetic triplets and real annotations. At inference it predicts the layers
and lesion mask from an OCT scan in one pass.

\FloatBarrier
\section{Additional Evaluations}

\subsection{Controlled Comparison with Related Augmentation Methods}
With the same local renderer, RetinaMorph reduces response MAE relative to GeoGAN from 8.69 to 6.21\,px on DukeDME and from 8.13 to 5.10\,px on Aier-AMD (Table~\ref{tab:related_methods}). Lesion Dice increases from 0.6494 to 0.6571 and from 0.3629 to 0.3709, respectively.

\begin{table}[!htb]
\centering\small
\setlength{\tabcolsep}{4pt}
\renewcommand{\arraystretch}{1.10}
\begin{tabular*}{\textwidth}{@{\extracolsep{\fill}}lrrrrr@{}}
\toprule
& \multicolumn{3}{c}{Segmentation and boundary response} & \multicolumn{2}{c@{}}{Reconstruction}\\
\cmidrule(lr){2-4}\cmidrule(l){5-6}
Method & Les-Dice $\uparrow$ & N-Dice $\uparrow$ & Response MAE (px) $\downarrow$ & ROI SSIM & Outside MAE\\
\midrule
\multicolumn{6}{@{}l}{\textit{DukeDME}}\\
GeoGAN & 0.6271 & 0.8104 & 8.6945 & 0.1128 & 0.0508\\
LeFusion (OCT) & 0.6335 & 0.8075 & 10.4722 & 0.1597 & 0.0033\\
GeoGAN + local renderer & 0.6494 & 0.8134 & 8.6945 & 0.1759 & 0.0117\\
Placement-controlled Copy-Paste & 0.5936 & 0.8007 & 10.4722 & 0.0927 & 0.0033\\
RetinaMorph & \textbf{0.6571} & \textbf{0.8156} & \textbf{6.2074} & 0.1817 & 0.0012\\
\midrule
\multicolumn{6}{@{}l}{\textit{Aier-AMD}}\\
GeoGAN & 0.3556 & 0.5909 & 8.1304 & 0.3003 & 0.0441\\
LeFusion (OCT) & 0.3569 & 0.5813 & 9.5044 & 0.3586 & 0.0059\\
GeoGAN + local renderer & 0.3629 & 0.6010 & 8.1304 & 0.3795 & 0.0118\\
Placement-controlled Copy-Paste & 0.3088 & 0.5795 & 9.5044 & 0.2469 & 0.0059\\
RetinaMorph & \textbf{0.3709} & \textbf{0.6085} & \textbf{5.1043} & 0.3842 & 0.0013\\
\bottomrule
\end{tabular*}
\caption{Joint segmentation, boundary responses, and local OCT reconstruction. We use the same reference responses and evaluation procedure for all response MAEs. For RetinaMorph, ROI SSIM comes from the explicit-structure configuration in Table~\ref{tab:renderer_structure_inputs}(a). Outside MAE comes from the full local renderer in Table~\ref{tab:renderer_localization}(a).}
\label{tab:related_methods}
\end{table}
\FloatBarrier

\subsection{Reliability of Boundary Completion and Response Calibration}
Masking a visible interval in held-out healthy HCMS scans gives an observed
target for evaluating the lesion-excluded completion model. The mean absolute
error in the masked interval is 1.6358 px. After perturbing the baselines at the measured completion-error scale, response subspace similarity remains 0.9299 on DukeDME and 0.9189 on Aier-AMD. Retained completions have lower boundary uncertainty and smaller join errors on both datasets (Table~\ref{tab:completion_reliability}).

\begin{table}[!htb]
\centering\small
\setlength{\tabcolsep}{5pt}
\renewcommand{\arraystretch}{1.08}
\begin{tabular*}{\textwidth}{@{\extracolsep{\fill}}lcc@{}}
\toprule
\multicolumn{3}{@{}l}{\textit{(a) Healthy completion on held-out HCMS}}\\
Masked-boundary MAE (px) & 95th-percentile error (px) & Uncertainty--error correlation ($\rho$)\\
1.6358 & 4.0626 & 0.6763\\
\midrule
\textit{(b) Baseline perturbation} & DukeDME & Aier-AMD\\
Increase in response MAE (px) & $+0.6286$ & $+0.7150$\\
Subspace similarity & 0.9299 & 0.9189\\
Change in generated geometry (px) & 0.7698 & 0.7246\\
\midrule
\textit{(c) Real-reference completion screening} & DukeDME & Aier-AMD\\
Accepted / evaluated & 16/20 (80.0\%) & 24/35 (68.6\%)\\
Boundary uncertainty, accepted / rejected (px) & 0.10 / 0.25 & 0.14 / 0.28\\
Join mismatch, accepted / rejected (px) & 1.9 / 4.0 & 2.3 / 3.9\\
Masked width, accepted / rejected (px) & 47 / 110 & 56 / 115\\
\bottomrule
\end{tabular*}
\caption{Reference completion, propagation of baseline error, and screening
of reference completions before response calibration. The 24 Aier-AMD
calibration cases yielded 35 lesion-level or local completion candidates,
of which 24 passed the reliability screen.}
\label{tab:completion_reliability}
\end{table}
\FloatBarrier

RetinaMorph achieves lower held-out response MAE than the class-mean predictor in all four leave-one-out comparisons. Response error decreases with calibration set size in all four groups (Table~\ref{tab:calibration_stability}). The full DukeDME fit retains three
modes. Leaving out one patient yields rank two, so its similarity of 0.8702
uses the common rank-two space. The calibration-size comparison reports
pixel error on DukeDME and normalized response error on Aier-AMD.
The two-patient DukeDME endpoint uses both patients in the same fit.

\begin{table}[!htb]
\centering\small
\setlength{\tabcolsep}{4pt}
\renewcommand{\arraystretch}{1.10}
\begin{tabular*}{\textwidth}{@{\extracolsep{\fill}}llccccc@{}}
\toprule
\multicolumn{7}{@{}l}{\textit{(a) Leave-one-out (LOO) comparison}}\\
Branch/class & Calibration pool & Full rank & LOO rank & \shortstack{RetinaMorph\\MAE (px)} & \shortstack{Class mean\\MAE (px)} & \shortstack{Subspace\\similarity}\\
\midrule
DukeDME IRF & 2 patients & 3 & 2 & 7.7565 & 9.9554 & 0.8702\\
Aier CNV & 8 cases & 2 & 2 & 5.6906 & 7.1527 & 0.9178\\
Aier PED & 8 cases & 2 & 2 & 6.5107 & 7.8125 & 0.8849\\
Aier Drusen & 8 cases & 2 & 2 & 5.9471 & 6.4480 & 0.8165\\
\midrule
\multicolumn{7}{@{}l}{\textit{(b) Sensitivity to the number of calibration patients or cases}}\\
\multicolumn{2}{@{}l}{Branch/class} & \multicolumn{2}{l}{Calibration size} & \multicolumn{3}{l}{Response error at each size}\\
\multicolumn{2}{@{}l}{DukeDME IRF} & \multicolumn{2}{l}{1 / 2 patients} & \multicolumn{3}{l}{8.4304 / 7.1203 px}\\
\multicolumn{2}{@{}l}{Aier CNV} & \multicolumn{2}{l}{2 / 4 / 6 / 8 cases} & \multicolumn{3}{l}{0.306 / 0.253 / 0.205 / 0.170}\\
\multicolumn{2}{@{}l}{Aier PED} & \multicolumn{2}{l}{2 / 4 / 6 / 8 cases} & \multicolumn{3}{l}{0.310 / 0.264 / 0.207 / 0.181}\\
\multicolumn{2}{@{}l}{Aier Drusen} & \multicolumn{2}{l}{2 / 4 / 6 / 8 cases} & \multicolumn{3}{l}{0.334 / 0.289 / 0.240 / 0.222}\\
\bottomrule
\end{tabular*}
\caption{Response calibration. (a) On DukeDME, we recalibrate on one patient
and evaluate on the other, then swap their roles. On Aier-AMD, we repeat
calibration within each class, leaving out one case at a time. (b) We vary
the calibration set size from one to two patients on DukeDME and from two
to eight cases per class on Aier-AMD.}
\label{tab:calibration_stability}
\end{table}
\FloatBarrier

\subsection{Candidate Filtering and Threshold Validation}
Candidate QC checks the host-layer interval and calibrated response ranges. It does not use the LPC score as an acceptance criterion.
Table~\ref{tab:completion_reliability}(c) summarizes the screening of local
reference completions before response calibration. Table~\ref{tab:candidate_filtering}
tracks synthetic candidates through QC.

We used retained real responses to check the scale of the structural
tolerances and reconstructions from the development split to check the
image residuals. Individual rules and their joint effect were checked on
a separate validation split, with the final configuration fixed before test
evaluation. Table~\ref{tab:candidate_filtering} reports the screening outcomes and the effect of varying one threshold at a time on a fixed candidate pool.

\begin{table}[!htb]
\centering\small
\setlength{\tabcolsep}{5pt}
\renewcommand{\arraystretch}{1.12}
\begin{tabular*}{\textwidth}{@{\extracolsep{\fill}}lcc@{}}
\toprule
\textit{(a) Generated candidate pool} & DukeDME & Aier-AMD\\
Accepted / rejected / rendered & 160 / 790 / 950 & 240 / 166 / 406\\
First failure, structure / response / image & 514 / 168 / 108 & 160 / 4 / 2\\
\midrule
\textit{(b) Effect of candidate filtering} & DukeDME & Aier-AMD\\
Projection correction ratio & 0.1875 & 0.1408\\
Reference-grid coverage, before / after & 0.8678 / 0.7890 & 0.8519 / 0.7425\\
Independent anatomy distance & 0.1443 & 0.1677\\
\midrule
\textit{(c) Single-cutoff replay} & DukeDME, saturation increase & Aier-AMD, projection ratio\\
Cutoff, lower / base / upper & 0.075 / 0.100 / 0.125 & 0.75 / 1.00 / 1.25\\
Accepted, lower / base / upper & 124 / 160 / 185 & 210 / 240 / 243\\
Rendered candidates in each replay & 950 & 406\\
\bottomrule
\end{tabular*}
\caption{QC outcomes, anatomical diagnostics, and single-cutoff sensitivity.
We compute the fraction of reference-grid cells occupied by response vectors separately before and after QC. Independent anatomy distance compares anatomical descriptor distributions of accepted samples and annotated generator-validation scans using one-dimensional Wasserstein-1 distance.
Each rejected candidate contributes to its first failed check in the
ordered sequence. Lower and upper cutoffs are 75\% and 125\% of the base.}
\label{tab:candidate_filtering}
\end{table}
\FloatBarrier

\subsection{Class-Wise Component Analysis on Aier-AMD}
On Aier-AMD, the full model achieves the highest lesion Dice for CNV, PED, and Drusen among the five configurations (Table~\ref{tab:class_components}).

\begin{table}[!htb]
\centering\small
\setlength{\tabcolsep}{8pt}
\renewcommand{\arraystretch}{1.10}
\begin{tabular*}{\textwidth}{@{\extracolsep{\fill}}lrrr@{}}
\toprule
Configuration & CNV & PED & Drusen\\
\midrule
Render-only & 0.3527 & 0.3753 & 0.2781\\
Morph-only & 0.3656 & 0.3808 & 0.2897\\
Class-mean response & 0.3730 & 0.3905 & 0.2943\\
Without feasibility projection & 0.3807 & 0.3951 & 0.2952\\
Full RetinaMorph & \textbf{0.3862} & \textbf{0.4014} & \textbf{0.2965}\\
\bottomrule
\end{tabular*}
\caption{Aier-AMD lesion Dice by biomarker class under five configurations.}
\label{tab:class_components}
\end{table}
\FloatBarrier

\subsection{Patient-Paired Analysis and a Second Segmentation Backbone}
RetinaMorph achieves higher mean Les-Dice than GeoGAN with both segmentation backbones (Table~\ref{tab:paired_segmentation}). With U-Net, the gains are 0.0300 on DukeDME and 0.0153 on Aier-AMD. With Swin-UNet, they are 0.0628 and 0.0233, respectively.

\begin{table}[!htb]
\centering\small
\setlength{\tabcolsep}{3pt}
\renewcommand{\arraystretch}{1.11}
\begin{tabular*}{\textwidth}{@{\extracolsep{\fill}}lllcclr@{}}
\toprule
Dataset & Metric & Baseline & Baseline mean $\pm$ SD & RetinaMorph mean $\pm$ SD & Paired $\Delta$ & 95\% CI\\
\midrule
\multicolumn{7}{@{}l}{\textit{U-Net}}\\
DukeDME & Les-Dice & GeoGAN & $0.6271\pm0.0243$ & $0.6571\pm0.0218$ & $+0.0300$ & $[+0.0030,+0.0570]$\\
Aier-AMD & Les-Dice & GeoGAN & $0.3556\pm0.0235$ & $0.3709\pm0.0426$ & $+0.0153$ & $[-0.0547,+0.0653]$\\
DukeDME & N-Dice & GeoGAN & $0.8104\pm0.0011$ & $0.8156\pm0.0030$ & $+0.0052$ & $[-0.0018,+0.0112]$\\
Aier-AMD & N-Dice & GeoGAN & $0.5909\pm0.0089$ & $0.6085\pm0.0131$ & $+0.0176$ & $[+0.0003,+0.0401]$\\
DukeDME & L-Dice & AILS & $0.8492\pm0.0014$ & $0.8567\pm0.0027$ & $+0.0075$ & $[+0.0020,+0.0129]$\\
Aier-AMD & L-Dice & CutMix & $0.8039\pm0.0005$ & $0.8130\pm0.0038$ & $+0.0091$ & $[+0.0001,+0.0179]$\\
\midrule
\multicolumn{7}{@{}l}{\textit{Swin-UNet}}\\
DukeDME & Les-Dice & GeoGAN & $0.5395\pm0.0296$ & $0.6023\pm0.0284$ & $+0.0628$ & $[+0.0247,+0.1334]$\\
Aier-AMD & Les-Dice & GeoGAN & $0.3413\pm0.0165$ & $0.3646\pm0.0175$ & $+0.0233$ & $[+0.0085,+0.0591]$\\
\bottomrule
\end{tabular*}
\caption{Patient-paired comparisons across datasets and segmentation backbones.
Mean $\pm$ SD is across three fixed training seeds. Patients are paired
between RetinaMorph and the corresponding baseline. Paired differences and
their 95\% confidence intervals (CI) are reported in Dice units.}
\label{tab:paired_segmentation}
\end{table}
\FloatBarrier

\subsection{Blinded Assessment of Anatomical Plausibility and Image Realism}
Two ophthalmologists blinded to image source rated realism and anatomical plausibility on five-point scales and classified each scan as real or synthetic. Each source contributed 25 images. Mean anatomical plausibility was 4.26 for RetinaMorph, 3.28 for GeoGAN, and 4.60 for real OCT (Table~\ref{tab:clinical_ratings}). The corresponding rates of real judgments were 68\%, 44\%, and 100\%.

\begin{table}[!htb]
\centering\small
\setlength{\tabcolsep}{5pt}
\renewcommand{\arraystretch}{1.10}
\begin{tabular*}{\textwidth}{@{\extracolsep{\fill}}llrrrr@{}}
\toprule
Source & Class & Images & Realism & Anatomical plausibility & Judged real (\%)\\
\midrule
\multicolumn{6}{@{}l}{\textit{(a) Pooled by source}}\\
Real OCT & All & 25 & 4.52 & 4.60 & 100.00\\
GeoGAN & All & 25 & 3.36 & 3.28 & 44.00\\
RetinaMorph & All & 25 & 4.20 & 4.26 & 68.00\\
\midrule
\multicolumn{6}{@{}l}{\textit{(b) Synthetic images by class. Values are shown as GeoGAN / RetinaMorph.}}\\
\multicolumn{2}{@{}l}{CNV} & 8 / 8 & 3.31 / 4.25 & 3.25 / 4.31 & 37.50 / 62.50\\
\multicolumn{2}{@{}l}{PED} & 8 / 8 & 3.38 / 4.31 & 3.38 / 4.38 & 50.00 / 75.00\\
\multicolumn{2}{@{}l}{Drusen} & 9 / 9 & 3.39 / 4.06 & 3.22 / 4.11 & 44.44 / 66.66\\
\bottomrule
\end{tabular*}
\caption{Blinded clinician ratings and real/synthetic judgments. Counts in (b) sum to 25 images per method in (a).}
\label{tab:clinical_ratings}
\end{table}
\FloatBarrier

\subsection{Computational Cost and Challenging Cases}
In a separate audit of 1,000 candidates, RetinaMorph accepted 168 samples.
Counting rejected attempts, offline generation took 8.4 s per accepted
sample, with 16.6 GB peak memory. Table~\ref{tab:generation_cost} also summarizes the failure modes and retained defects for oversized lesions and rare anatomy.

\begin{table}[!htb]
\centering\small
\setlength{\tabcolsep}{5pt}
\renewcommand{\arraystretch}{1.12}
\begin{tabular*}{\textwidth}{@{\extracolsep{\fill}}lrrrr@{}}
\toprule
\multicolumn{5}{@{}l}{\textit{(a) Computational cost on 1,000 attempted samples per method}}\\
Method & Attempted / accepted & s/accepted sample & Peak memory (GB) & Defective / accepted\\
\midrule
CutMix & 1000 / 1000 & 0.004 & 0.2 & ---\\
Copy-Paste & 1000 / 1000 & 0.007 & 0.3 & ---\\
RetinaMorph & 1000 / 168 & 8.4 & 16.6 & 6 / 168\\
\midrule
\multicolumn{5}{@{}l}{\textit{(b) Challenging-case analysis}}\\
Stratum & Attempted / accepted & \multicolumn{2}{l}{Main failure} & Defective / accepted\\
Oversized lesions & 100 / 17 & \multicolumn{2}{l}{Excessive displacement, layer compression} & 2 / 17\\
Rare anatomy & 100 / 11 & \multicolumn{2}{l}{Rare curvature, transition artifacts} & 4 / 11\\
\bottomrule
\end{tabular*}
\caption{Offline generation cost per accepted sample and failure analysis.
The first failures among the 832 rejected RetinaMorph attempts in (a) were
geometry (429), response (268), and image quality (135). Dashes denote
unreported measurements.}
\label{tab:generation_cost}
\end{table}
\FloatBarrier

\subsection{Cross-Disease Evaluation with Response Recalibration}
For retinal vein occlusion with macular edema (RVO-ME), we recalibrated the
response model on a small RVO subset with local intraretinal fluid.
Table~\ref{tab:rvo_transfer} compares the resulting augmentation with
standard augmentation and Copy-Paste. Compared with Copy-Paste, RetinaMorph increases lesion Dice from 0.6138 to
0.6744 and reduces mean absolute error from 3.0313 to 2.3581 px for the
external limiting membrane (ELM) and from 3.5217 to 2.5709 px for the
ellipsoid zone (EZ).

\begin{table}[!htb]
\centering\small
\setlength{\tabcolsep}{6pt}
\renewcommand{\arraystretch}{1.12}
\begin{tabular*}{\textwidth}{@{\extracolsep{\fill}}lrrrr@{}}
\toprule
Method & Lesion Dice $\uparrow$ & ELM MAE (px) $\downarrow$ & EZ MAE (px) $\downarrow$ & RPE MAE (px) $\downarrow$\\
\midrule
Standard augmentation & 0.5929 & 3.2317 & 3.7162 & 2.2110\\
Copy-Paste & 0.6138 & 3.0313 & 3.5217 & \textbf{2.1819}\\
RetinaMorph & \textbf{0.6744} & \textbf{2.3581} & \textbf{2.5709} & 2.2272\\
\bottomrule
\end{tabular*}
\caption{RVO-ME lesion segmentation and boundary localization following
response recalibration on a subset of the target disease. RPE denotes the
retinal pigment epithelium.}
\label{tab:rvo_transfer}
\end{table}
\FloatBarrier